\documentclass{ifacconf}

\usepackage{graphicx}      %
\usepackage{natbib}        %
\usepackage{amsmath,amssymb}
\usepackage{booktabs}
\usepackage{array}
\usepackage[hyphens]{url}  %
\usepackage{microtype}

\newcommand{\SMNVAR}{\mbox{SM-NVAR}}
\newcommand{\Tf}{T_{\mathrm f}}
\newcommand{\Ts}{T_{\mathrm s}}
\newcommand{\nrmse}{\mathrm{NRMSE}}
\begin{document}
\begin{frontmatter}

\title{Beyond Uniform Delays: Structured Memory for Nonlinear Vector Autoregressive Forecasting\thanksref{footnoteinfo}}

\thanks[footnoteinfo]{This work has been submitted to IFAC for possible publication.}

\author{Gonzalo Uribarri}
\address{MIDAS, Department of Computer and Systems Sciences, Stockholm University, Sweden (e-mail: gonzalo.uribarri@dsv.su.se).}

\begin{abstract}
In nonlinear vector autoregressive (NVAR) models, uniform delay grids trade
resolution against reach. Reorganizing the delay memory avoids this
trade-off and gives more accurate, more compact models. Structured-memory NVAR
(\SMNVAR{}) replaces the uniform delay grid and joint polynomial library of
next-generation reservoir computing (NGRC) with log-spaced delay blocks and
block-local polynomial features. A fast--slow experiment ($\sim$100$\times$
scale separation) shows its advantage over NGRC, especially for
hidden-state reconstruction. On 95 chaotic systems from \texttt{dysts},
\SMNVAR{} has the lowest overall error among fifteen models, including
zero-shot foundation models, and significantly outperforms NGRC models at
short and intermediate horizons with 32\% fewer features.
\end{abstract}


\end{frontmatter}

\section{Introduction}

Next-generation reservoir computing (NGRC) constructs nonlinear vector autoregressive (NVAR) models by expanding a uniform grid of delay coordinates into polynomial features and fitting a linear readout with ridge regression \citep{gauthier2021ngrc}. Phase-space reconstruction theory motivates using delayed observations as surrogate state coordinates \citep{takens1981detecting,bradley2015nonlinear}, on which the model learns an explicit, deterministic predictive map. For multiscale signals, however, a uniform grid couples temporal resolution to memory reach: closely spaced lags preserve recent detail but cover little history, whereas widely spaced lags reach farther into the past at coarser resolution. Adding lags rapidly enlarges the joint polynomial library, so preserving fine resolution across a long memory window is costly. In NGRC, lag spacing and grid length are therefore key model-selection choices.

\begin{figure*}[t]
  \centering
  \includegraphics[width=0.85\textwidth]{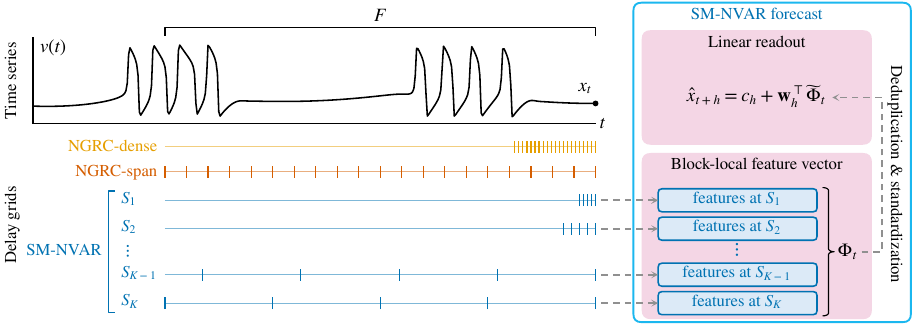}
  \caption{\textbf{Memory allocation and forecasting.}
  \SMNVAR{} combines block-local polynomial features across logarithmically
  spaced dilation scales within $F$, followed by a horizon-specific ridge readout.
  Top: the input $v(t)$ of the fast--slow system (Section~\ref{sec:rossler}) at
  $10.7\times$ separation. Below: delays of NGRC-dense, NGRC-span and the
  \SMNVAR{} blocks within $F$, with spacings in the NGRC-dense, $S_1$ and $S_2$
  rows drawn $3\times$ wider.}
  \label{fig:main}
\end{figure*}

Structured-memory NVAR (\SMNVAR{}) addresses both the resolution--reach trade-off and library growth by replacing NGRC's uniform grid with structured memory: logarithmically spaced delay blocks with block-local polynomial features (Fig.~\ref{fig:main}). Small dilations preserve recent detail, while large dilations extend memory. Restricting polynomial interactions to coordinates within each block controls the size of the feature library. This design brings together three established lines of work (Section~\ref{sec:background}): delay-embedding theory, identification of polynomial nonlinear autoregressive moving average models with exogenous inputs (NARMAX), and multiscale feature design. With block size, polynomial degree and target feature budget fixed, the only remaining memory-design choice in \SMNVAR{} is the receptive field $F$, which sets the memory reach. \SMNVAR{} uses no stochastic initialization and no per-system lag search, so it provides a baseline that is reproducible by construction. Its feature map is explicit and smaller than the joint polynomial library that NGRC would build on the same lags. Fitted by ridge regression and requiring no pretraining, it is a transparent reference for more complex forecasting models, such as foundation models, and a lightweight alternative to them.

In two complementary settings, we compare \SMNVAR{} with two NGRC grids, one with consecutive lags and one spanning the full memory window, and with ablations that each remove one of its two components. A controlled fast--slow experiment examines how memory geometry affects forecasting and hidden-state reconstruction as scale separation and forecast horizon vary. We then apply fixed architectural defaults to 95 systems from the \texttt{dysts} archive, comparing NVAR variants, linear controls and lightweight baselines, with zero-shot foundation models as descriptive reference points. In the controlled experiment, \SMNVAR{} is the only geometry that performs consistently well on both tasks. Under strong scale separation, it reconstructs the hidden state at horizons up to five periods of the fast oscillation with about half the error of the next-best geometry. On the archive, \SMNVAR{} has the lowest overall error and the best average rank of the fifteen models. It significantly outperforms both NGRC grids at short and intermediate horizons, with $32.1\%$ fewer features on average and less than a third of their fitting time. Code, full protocol details and supplementary results are available in the repository \url{https://doi.org/10.5281/zenodo.24182148}.

\section{Background and related work}
\label{sec:background}

Three established lines of work contribute to the memory design of \SMNVAR{}.

\textit{Delay-embedding theory.}
Embedding theorems establish when delayed observations reconstruct the
underlying dynamics and provide coordinates for predicting observed or hidden
variables \citep{takens1981detecting}. With finite, noisy
data, useful delays depend on the system, data quality and prediction task
\citep{bradley2015nonlinear}, and poorly chosen delays amplify noise
\citep{casdagli1991statespace}. Work on embedding parameters
emphasizes the total embedding window rather than lag and dimension
separately, with about one characteristic period as a practical reference
\citep{kugiumtzis1996window}. Nonuniform embeddings use delays at several
scales \citep{pecora2007unified}. Treating embedding as a prediction-driven
modeling problem, \citet{judd1998embedding} singled out multiple time scales
as a challenge. \SMNVAR{} addresses this challenge without searching for an
embedding system by system or learning one with a neural network
\citep{uribarri2020structure,uribarri2022embeddings}. It makes the embedding
window the only memory-design choice and fixes the allocation of delays
inside it under a feature budget, with logarithmic dilations covering the
time scales within the window (Fig.~\ref{fig:main}). Because
this allocation preserves fine resolution near the forecast origin as the
window grows, the window can be set safely with a margin above one dominant
period.

\textit{Polynomial NARMAX identification.}
NVAR models are polynomial nonlinear autoregressive models, a subclass of
NARMAX models \citep{leontaritis1985narmax,billings2013nonlinear}, in which
controlling the size of the term library is a long-standing identification
problem. Classical NARMAX identification keeps only the terms selected for each system
by forward-regression orthogonal least squares (FROLS,
\citealp{billings1989mimo}). NGRC \citep{gauthier2021ngrc} instead keeps
every term of the joint library and, as in regularized identification
\citep{schoukens2019nonlinear}, shrinks the coefficients by ridge regression. \SMNVAR{} takes a third route: it prescribes
the permitted interactions before fitting and estimates all retained terms
jointly by ridge regression. Its inductive bias is that nonlinear
interactions matter most among observations at the same time scale:
products are formed only among the coordinates of one delay block, and the
contributions of different scales add up
(Equation~\eqref{eq:smnvar-additive}). Because every block contains the
current observation, products between the present and each scale are kept.
This keeps the library compact, and every feature remains explicit: a block
of five lags has 55 monomials up to degree three, so the library grows
linearly with the number of scales, whereas a joint cubic library grows
with the cube of the number of lags.

\textit{Multiscale feature design.}
Random convolutional kernel transform (ROCKET) classifiers and their
successors use exponentially spaced dilations that give each factor-of-two
range of dilations a similar share of features
\citep{dempster2020rocket,dempster2021minirocket,uribarri2024detachrocket}.
Similarly, structured global convolution (SGConv), motivated by deep
state-space sequence models, gives each doubling of kernel length the same
number of parameters. \citet{li2023sgconv} identify this sub-linear growth
of parameters with kernel length as critical to the success of these models.
\SMNVAR{} applies this allocation to delay blocks. Unlike the ROCKET family,
which pools responses across time and discards the timing information that
forecasting relies on, it keeps the timing of each observation relative to
the forecast origin.
\SMNVAR{} combines these three ingredients in one fixed, explicit delay memory.

\section{Budgeted structured memory}
\label{sec:model}

\textit{Block-local polynomial memory.}
Let $x_t\in\mathbb R$ denote the most recent observation. For each selected
integer dilation $S\in\mathbb{S}$, define the delay block
$b_S(t)=(x_{t-jS})_{j=0}^{D-1}$, with $D=5$. For a forecast horizon $h$
samples ahead, \SMNVAR{} assumes the additive predictor of
Equation~\eqref{eq:smnvar-additive}, with intercept $c_h$ and block
contributions $f_{h,S}$.
Each block function is parameterized by polynomial features of total degree
at most $P=3$. Writing $\mathcal M_{1:P}(b)$ for the nonconstant monomials
in block $b$, Equation~\eqref{eq:smnvar-features} collects these features into
a shared vector (Fig.~\ref{fig:main}).
\begin{equation}
\label{eq:smnvar-additive}
\widehat{x}_{t+h}
=
c_h+\sum_{S\in\mathbb{S}}f_{h,S}\!\left(b_S(t)\right).
\end{equation}
\begin{equation}
\label{eq:smnvar-features}
\Phi_t
=
\operatorname{uniq}\!\left(
\operatorname{concat}_{S\in\mathbb{S}}
\mathcal M_{1:P}\!\left(b_S(t)\right)
\right).
\end{equation}
Here $\operatorname{uniq}$ retains one copy of each shared monomial.

\textit{Horizon-specific ridge readout.}
Let $\widetilde{\Phi}_t$ denote the features standardized using training-set
statistics. The predictor is equivalently
$\widehat{x}_{t+h}=c_h+\mathbf w_h^\top\widetilde{\Phi}_t$:
each $f_{h,S}$ groups the weighted features assigned to block $S$, with shared
terms assigned once. The feature vector is shared across horizons, but each
horizon receives its own ridge fit, which estimates all block coefficients
and the intercept jointly. The penalty of each fit is selected from the
thirteen powers of ten $10^{-9},\ldots,10^{3}$ by the leave-one-out ridge
criterion, which has a closed form and is computationally efficient. Because
the delay windows of neighboring training rows overlap, the criterion serves
only to select the penalty, not to estimate forecasting performance. The
targets are the future values $x_{t+h}$ themselves, not increments, and each
per-horizon fit is a direct $h$-step-ahead predictor, never an iterated
one-step model. This avoids recursive error accumulation, although the
horizon-specific predictors are then not constrained to be iterates of one
dynamical model.

\textit{Logarithmic memory under a feature budget.}
The receptive field $F$, the embedding window of Section~\ref{sec:background},
sets the memory reach. Rather than selecting $F$ by forecasting performance, we use the fixed
calibration rule $F=\operatorname{round}(1.5\,\Ts)$, where $\Ts$ is the
dominant spectral period in samples. The maximum dilation is
$S_{\max}=\lceil F/(D-1)\rceil$, so the widest block reaches at least
$F$ samples into the past (Fig.~\ref{fig:main}).
For $K>1$ scales, logarithmic targets
$\overline S_i=S_{\max}^{\,i/(K-1)}$, $i=0,\ldots,K-1$, are projected onto
distinct integers while preserving both endpoints. We choose $K$ to make
the unique feature count closest to $B=2000$, allowing $0.5\%$ overshoot.
If the window admits too few scales to reach this target, all dilations
$\{1,\ldots,S_{\max}\}$ are used: logarithmic and uniform
placement then coincide, and the library remains below the target budget.
Exact construction rules are given in the repository.

\textit{Ablations.}
Two ablations each remove one component of \SMNVAR{} and keep the window $F$,
the target budget $B$, the degree $P=3$ and the ridge readout.
\SMNVAR{}-uniform keeps the delay blocks but spaces their dilations uniformly.
\SMNVAR{}-blockless keeps logarithmic placement but replaces the blocks with
one joint cubic library, which the budget limits to 21 lags: lag 0 and 20
logarithmically spaced lags up to $F$ (2,023 features).

\section{Controlled fast--slow experiment}
\label{sec:rossler}

\begin{table*}[t]
  \centering\footnotesize
  \caption{Comparison on all 95 systems: geometric-mean NRMSE by horizon and overall (all 665 system--horizon pairs), and average rank among the fifteen models, ranked within each pair. Displayed multiples of the Lyapunov time $T_{\mathrm L}$ are medians across systems. Best in bold, second best underlined. The fifteen-model comparison is descriptive.}
  \label{tab:reference}
  \setlength{\tabcolsep}{2pt}
  \newlength{\archivevaluewidth}
  \settowidth{\archivevaluewidth}{\textbf{0.000}}
  \newlength{\archivehorizonwidth}
  \settowidth{\archivehorizonwidth}{$h_2\approx 0.044\,T_{\mathrm L}$}
  \setlength{\archivehorizonwidth}{1.2\archivehorizonwidth}
  \begin{tabular}{>{\raggedright\arraybackslash}p{\archivehorizonwidth}>{\raggedleft\arraybackslash}p{\archivevaluewidth}>{\raggedleft\arraybackslash}p{\archivevaluewidth}>{\raggedleft\arraybackslash}p{\archivevaluewidth}>{\raggedleft\arraybackslash}p{\archivevaluewidth}>{\raggedleft\arraybackslash}p{\archivevaluewidth}>{\raggedleft\arraybackslash}p{\archivevaluewidth}>{\raggedleft\arraybackslash}p{\archivevaluewidth}p{\dimexpr\archivevaluewidth/2-\tabcolsep\relax}>{\raggedleft\arraybackslash}p{\archivevaluewidth}>{\raggedleft\arraybackslash}p{\archivevaluewidth}>{\raggedleft\arraybackslash}p{\archivevaluewidth}>{\raggedleft\arraybackslash}p{\archivevaluewidth}>{\raggedleft\arraybackslash}p{\archivevaluewidth}p{\dimexpr\archivevaluewidth/2-\tabcolsep\relax}>{\raggedleft\arraybackslash}p{\archivevaluewidth}>{\raggedleft\arraybackslash}p{\archivevaluewidth}>{\raggedleft\arraybackslash}p{\archivevaluewidth}}
    \toprule
    & \multicolumn{8}{c}{NVAR and linear controls} & \multicolumn{6}{c}{Other baselines} & \multicolumn{3}{c}{Zero-shot models} \\
    \cmidrule(lr){2-9}\cmidrule(l{\archivevaluewidth}r){10-15}\cmidrule(lr){16-18}
    Horizon & \makebox[0.9em][l]{\rotatebox{65}{\strut \SMNVAR{}}} & \makebox[0.9em][l]{\rotatebox{65}{\strut \SMNVAR{}-uniform}} & \makebox[0.9em][l]{\rotatebox{65}{\strut \SMNVAR{}-blockless}} & \makebox[0.9em][l]{\rotatebox{65}{\strut NGRC-dense}} & \makebox[0.9em][l]{\rotatebox{65}{\strut NGRC-span}} & \makebox[0.9em][l]{\rotatebox{65}{\strut Linear-geometry}} & \makebox[0.9em][l]{\rotatebox{65}{\strut Linear-capacity}} &  & \makebox[0.9em][l]{\rotatebox{65}{\strut Auto-ARIMA}} & \makebox[0.9em][l]{\rotatebox{65}{\strut AutoETS}} & \makebox[0.9em][l]{\rotatebox{65}{\strut MiniRocket}} & \makebox[0.9em][l]{\rotatebox{65}{\strut Simplex}} & \makebox[0.9em][l]{\rotatebox{65}{\strut NARMAX}} &  & \makebox[0.9em][l]{\rotatebox{65}{\strut Chronos-2}} & \makebox[0.9em][l]{\rotatebox{65}{\strut TimesFM 2.5}} & \makebox[0.9em][l]{\rotatebox{65}{\strut TiRex}} \\
    \midrule
    $h_1$: one step & \textbf{0.023} & 0.024 & \underline{0.024} & 0.026 & 0.055 & 0.049 & 0.049 &  & 0.057 & 0.099 & 0.140 & 0.125 & 0.040 &  & 0.073 & 0.058 & 0.050 \\
    $h_2\approx 0.044\,T_{\mathrm L}$ & \textbf{0.036} & \underline{0.038} & 0.039 & 0.045 & 0.086 & 0.108 & 0.108 &  & 0.136 & 0.229 & 0.184 & 0.166 & 0.078 &  & 0.112 & 0.117 & 0.103 \\
    $h_3\approx 0.11\,T_{\mathrm L}$ & \textbf{0.086} & \underline{0.090} & 0.092 & 0.117 & 0.166 & 0.283 & 0.282 &  & 0.377 & 0.558 & 0.268 & 0.236 & 0.198 &  & 0.235 & 0.278 & 0.266 \\
    $h_4\approx 0.28\,T_{\mathrm L}$ & \textbf{0.244} & \underline{0.251} & 0.252 & 0.336 & 0.361 & 0.581 & 0.580 &  & 0.784 & 1.179 & 0.443 & 0.318 & 0.485 &  & 0.472 & 0.541 & 0.570 \\
    $h_5\approx 0.68\,T_{\mathrm L}$ & \underline{0.433} & 0.441 & 0.445 & 0.576 & 0.561 & 0.739 & 0.737 &  & 0.996 & 1.725 & 0.719 & \textbf{0.427} & 0.720 &  & 0.713 & 0.735 & 0.778 \\
    $h_6\approx 1.6\,T_{\mathrm L}$ & \underline{0.659} & 0.672 & 0.669 & 0.758 & 0.841 & 0.815 & 0.814 &  & 1.046 & 1.978 & 1.107 & \textbf{0.596} & 0.840 &  & 0.866 & 0.855 & 0.881 \\
    $h_7\approx 4.0\,T_{\mathrm L}$ & \underline{0.827} & 0.837 & 0.840 & 0.868 & 1.006 & 0.863 & 0.860 &  & 1.054 & 2.325 & 1.535 & \textbf{0.811} & 0.907 &  & 0.938 & 0.943 & 0.935 \\
    \midrule
    overall & \textbf{0.170} & \underline{0.176} & 0.177 & 0.208 & 0.280 & 0.333 & 0.333 &  & 0.426 & 0.737 & 0.450 & 0.317 & 0.288 &  & 0.340 & 0.347 & 0.338 \\
    average rank & \textbf{3.94} & 4.57 & \underline{4.15} & 4.33 & 8.53 & 7.97 & 8.11 &  & 10.95 & 14.09 & 11.43 & 8.29 & 6.87 &  & 8.75 & 9.12 & 8.91 \\
    \bottomrule
  \end{tabular}
\end{table*}

To examine memory allocation under controlled scale separation, a slowed
chaotic R\"ossler system $\mathbf s=(s_1,s_2,s_3)$
\citep{rossler1976continuous} drives an excitable FitzHugh--Nagumo neuron
\citep{fitzhugh1961impulses,nagumo1962active} through its input current,
with no feedback from the neuron:
\begin{align}
  \dot v &= v-\tfrac{v^3}{3}-w+I(s_1), &\dot w &= 0.08\,(v+0.7-0.8w),\nonumber\\
  \dot s_1 &= \epsilon_{\mathrm s}(-s_2-s_3), &\dot s_2 &= \epsilon_{\mathrm s}(s_1+0.2s_2),\label{eq:fhn-rossler}\\
  \dot s_3 &= \epsilon_{\mathrm s}\big(0.2+s_3(s_1-5.7)\big),\nonumber
\end{align}
Here $I(s_1)=0.31+0.40(s_1-\mu_{s_1})/\sigma_{s_1}$, where $\mu_{s_1}$ and
$\sigma_{s_1}$ are a fixed reference mean and standard deviation of $s_1$,
so that changing $\epsilon_{\mathrm s}$ changes the driver's speed but not
the current range. Models observe only $v$. They forecast $v$
($v\!\to\!v$) or solve a soft-sensor task, reconstructing the hidden driver
state ($v\!\to\!\mathbf s$). The readouts for this task are trained and
scored on the driver state, which the one-way coupling leaves unaffected by
the neuron. At $h=1$ the hidden task is chiefly state reconstruction, while
longer horizons also require forecasting. Varying only the driver rate
through $\epsilon_{\mathrm s}$ produces moderate ($10.7\times$) and strong
(approximately $100\times$) separation (Fig.~\ref{fig:main} shows
$v(t)$ at $10.7\times$). At 20 samples per fast period $\Tf$, the training
set spans 16 slow periods and the test set four (32,000 and 8,000
observations at $100\times$; 3,413 and 853 at $10.7\times$). Gaussian
noise at $2\%$ of the clean training signal's standard deviation is added
to $v$ only, in training and testing. All evaluation
targets are clean. Each separation is simulated in five realizations,
which differ in the initial state of the driver and in the noise, and are
shared across models (integration settings in the repository). With five
realizations, the comparisons are descriptive and no significance tests are
applied.

\begin{figure}[t]
  \centering
  \includegraphics[width=\columnwidth]{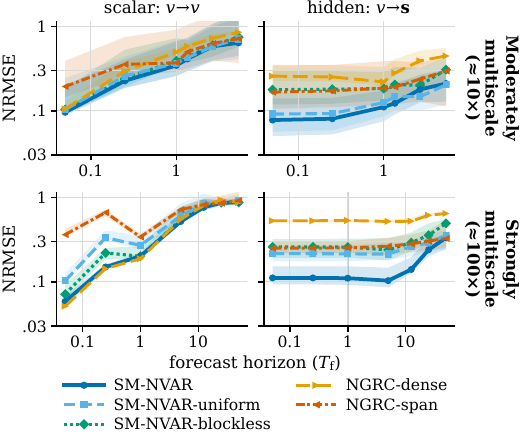}
  \caption{\textbf{Controlled fast--slow experiment.}
  Test NRMSE for \SMNVAR{}, its two ablations and two NGRC grids on scalar forecasting and hidden-state
  reconstruction, at 20 samples per fast period $\Tf$: median (lines) and range
  (shaded) over five realizations of the driver's initial state and the noise.
  The gray dotted line marks $\nrmse=1$.}
  \label{fig:fastslow}
\end{figure}

We compare \SMNVAR{}, its ablations \SMNVAR{}-uniform and \SMNVAR{}-blockless
(Section~\ref{sec:model}), and two NGRC grids. Each grid is, like
\SMNVAR{}-blockless, a joint cubic expansion of 21 lags with 2,023 features.
NGRC-dense uses consecutive lags, preserving one-sample resolution but
covering only the recent past. NGRC-span spreads its lags uniformly across
the full receptive field $F$, extending memory at the cost of temporal
resolution. Lacking both components of \SMNVAR{}, NGRC-span completes a
$2\times2$ design with \SMNVAR{} and its two ablations.
Here the slow period is known, so $F$ is set directly to 1.5 slow periods
of the driver (3,000 and 320 samples) rather than from an estimated $\Ts$.
All models share the ridge readout of Section~\ref{sec:model} and the
target budget of approximately 2,000 features. \SMNVAR{} realizes 1,997 features on 44
dilation scales at $100\times$ and 1,985 on 49 at $10.7\times$, and
\SMNVAR{}-uniform 1,963 on 40 and 1,995 on 44. Every horizon is scored on
the same clean evaluation targets by the normalized root-mean-square error
(NRMSE): the root-mean-square error divided by the standard deviation of
those targets. The denominator is thus fixed across horizons, and predicting
the target mean gives $\nrmse=1$. The hidden-state error averages the three
per-channel NRMSEs.

Fig.~\ref{fig:fastslow} shows that the benefit of combining short and long
dilations depends on the forecasting regime. Under strong scale separation,
\SMNVAR{} is particularly effective at hidden-state reconstruction: it is
the most accurate model in all five realizations up to 25 fast periods,
consistent with its ability to preserve local detail while observing
enough history to infer the slow state. For scalar forecasting at this separation, it has the
lowest median error at five and 12.5 fast periods and is slightly behind
NGRC-dense at shorter horizons. At the two longest horizons, the scalar
errors of all models approach $\nrmse=1$ and their order varies across
realizations. Neither component alone reproduces \SMNVAR{}'s hidden-state
advantage under strong separation: up to five fast periods, the median
error is 0.10--0.11 for \SMNVAR{}, 0.21--0.22 for \SMNVAR{}-uniform and
0.24--0.26 for \SMNVAR{}-blockless, 0.25--0.27 for
NGRC-span and 0.52--0.54 for NGRC-dense. Under moderate separation,
NGRC-span becomes more competitive, since it covers the relevant history
with a lag spacing that is not coarse relative to the fast dynamics. At this separation, \SMNVAR{} has the lowest median error on both
tasks up to about one fast period, while \SMNVAR{}-uniform, which allocates more blocks
to large dilations, has the lowest median hidden-state
error at the two longest horizons. \SMNVAR{} is the only
geometry that performs consistently well on both tasks at both separations,
with a median error that is the lowest or second-lowest at 24 of the 26
task--horizon pairs.

\section{Evaluation on the \NoCaseChange{\texttt{dysts}} archive}
\label{sec:archive}

\subsection{Experimental setup}

\textit{Data.}
We evaluate \SMNVAR{} on the \texttt{dysts} archive of chaotic systems
\citep{gilpin2021chaos,gilpin2023modelscale}, forecasting the first
coordinate from its own history with one default configuration for all
systems. Of 134 cached systems, 96 pass a decorrelation screen designed to
remove periodic and quasiperiodic systems and to retain those whose
predictability decays with horizon (details in the repository). The screen
is not a chaos certification. Excluding PanXuZhou, whose trajectory later
collapses to a fixed point, leaves 95 systems for scoring. Seven
geometrically spaced horizons $h_1,\ldots,h_7$ run from one sample to about
four Lyapunov times $T_{\mathrm L}$ (from the archive metadata), giving 665
system--horizon pairs. The first 16,384 samples of each system's trajectory
are reserved for calibration: they set $\Ts$, hence $F$, and the noise level,
and are never used for fitting or scoring. Five non-overlapping train--test
segments (replicates) follow, each with at least 6,000 training rows
(forecast origins) and 512 clean test targets shared by all horizons and
models. Gaussian noise at $2\%$ of the clean signal's standard deviation is
added to inputs and training targets.

\textit{Compared models.}
Table~\ref{tab:reference} compares fifteen models in three groups. Seven
NVAR and linear models share the ridge readout of Section~\ref{sec:model}:
\textbf{\SMNVAR{}}, its ablations \textbf{\SMNVAR{}-uniform} and
\textbf{\SMNVAR{}-blockless}, the grids \textbf{NGRC-dense} and
\textbf{NGRC-span}, and two linear controls. \textbf{Linear-geometry} keeps
the lags of \SMNVAR{} with linear terms only. \textbf{Linear-capacity} keeps
\SMNVAR{}'s feature target but at degree one, so it uses every dilation the
window admits and realizes at most 1,388 features. Five lightweight
baselines are fitted to each system (settings in the repository).
\textbf{Simplex} projection \citep{sugihara1990nonlinear} forecasts by
nearest neighbors in a uniform delay embedding estimated from each training
set. \textbf{MiniRocket} \citep{dempster2021minirocket}, in its
deterministic version, fits ridge readouts to 2,016 convolutional features
of the last $F+1$ samples. \textbf{NARMAX} fits one polynomial model per
horizon, with at most 15 terms (the SysIdentPy default) selected by FROLS
\citep{lacerda2020sysidentpy}. Non-seasonal \textbf{Auto-ARIMA} and
\textbf{AutoETS} \citep{hyndman2008automatic,hyndman2002statespace} iterate
their fitted recursions, whereas all other fitted models predict each
horizon directly. The foundation models \textbf{Chronos-2}
\citep{ansari2025chronos2}, \textbf{TimesFM~2.5} \citep{das2024timesfm} and
\textbf{TiRex} \citep{auer2025tirex} are used zero-shot, as in
\citet{zhang2025zeroshot}. They forecast from the 2,048 noisy observations
preceding each forecast origin and are scored on their median forecast. All
fifteen models are deterministic on the archive: none uses random
initialization or gradient-based training on it. No model setting is chosen
on the test sets: \SMNVAR{}'s defaults were fixed before the archive
evaluation, and all other selections use only the calibration block or the
training sets.

\textit{Feature counts.}
\SMNVAR{}, \SMNVAR{}-uniform and Linear-capacity target about 2,000
features, and the NGRC grids and \SMNVAR{}-blockless have 2,023. On 61
systems (hereafter saturated), the window admits too few dilations for
\SMNVAR{} to reach the target (Section~\ref{sec:model}), so \SMNVAR{}
coincides with \SMNVAR{}-uniform, and Linear-capacity with Linear-geometry.
\SMNVAR{} realizes \mbox{1,913--2,009} features on the 34 unsaturated
systems and 1,374 on average over all 95, $32.1\%$ fewer than the grids.

\textit{Scoring and statistical tests.}
Forecasts are scored by NRMSE against the clean test targets
(Section~\ref{sec:rossler}), and scores are averaged over replicates.
Because errors span more than an order of magnitude across systems and
horizons, means over horizons and systems are geometric, so that equal
relative improvements count equally \citep{fleming1986lie}. Ranks, computed
within each system--horizon pair, do not depend on this choice. All errors
are $h$-step-ahead prediction errors from observed history, not free-run
simulation errors. The seven NVAR and linear models are also ranked among
themselves and compared statistically in four horizon groups: all horizons,
short ($h_1$--$h_3$), intermediate ($h_4$--$h_5$) and long ($h_6$--$h_7$).
In each group, per-system mean ranks over the group's horizons enter a
Friedman test, which gates two-sided paired Wilcoxon signed-rank tests
between all 21 model pairs \citep{demsar2006statistical}. One Holm
correction covers all 84 Wilcoxon tests at $\alpha=0.05$.

\begin{figure}[t]
  \centering
  \includegraphics[width=\columnwidth]{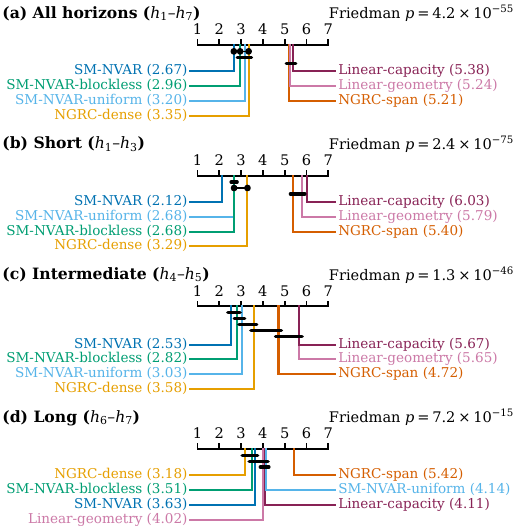}
  \caption{\textbf{Archive ranks by horizon group.} Average rank among the
  seven models compared statistically, over 95 systems, ranked within each
  system--horizon pair (lower is better). These ranks differ from
  Table~\ref{tab:reference}, which ranks fifteen models. Black bars join
  models that the Holm-corrected paired Wilcoxon tests on per-system mean
  ranks do not separate. Where a group skips a model ranked between its
  members, the members are marked by connected dots instead.}
  \label{fig:ranks}
\end{figure}

\subsection{Results}

\SMNVAR{} has the lowest overall error and the best average rank of the
fifteen models (Table~\ref{tab:reference}). Among the seven models compared
statistically (Fig.~\ref{fig:ranks}), it ranks first over all horizons and at
short and intermediate horizons. The paired tests separate it from all six
other models at short horizons and from all but \SMNVAR{}-blockless at
intermediate horizons. A descriptive check with the symmetric mean absolute
percentage error (sMAPE, details in the repository) gives \SMNVAR{} the best
average rank (2.01) and the lowest geometric mean (20.6\%) among \SMNVAR{},
\SMNVAR{}-uniform, the NGRC grids and the linear controls. \SMNVAR{} is also
fast to fit: fitting time follows the realized feature count, and on a
laptop CPU its median run over all seven horizons takes 17\,s, against
61--63\,s for the NGRC grids (timings of all models in the repository).

The ablations support both components of \SMNVAR{}. On the 34 unsaturated
systems, \SMNVAR{} has lower per-system error (geometric mean over the seven
horizons) than \SMNVAR{}-uniform on 31, with a median reduction of $6.9\%$,
and the paired tests separate the two in every horizon group. Spacing
NGRC-span's lags logarithmically (\SMNVAR{}-blockless) lowers its error on 84
of the 95 systems. Replacing that joint library with block-local features
(\SMNVAR{}) lowers the error of \SMNVAR{}-blockless on 60 of the 95 (median
reduction $2.5\%$). The paired tests separate \SMNVAR{} from \SMNVAR{}-blockless at
short horizons. Block-local features thus help most at short horizons and,
as in Section~\ref{sec:rossler}, in hidden-state reconstruction. \SMNVAR{}'s
advantage does not come from a difference in feature count. On the 34
unsaturated systems, where it has about as many features as
\SMNVAR{}-blockless and the NGRC grids, it has lower per-system error than
\SMNVAR{}-blockless on 22 (median reduction $4.6\%$) and than NGRC-dense on
21 ($10.0\%$), and a lower geometric-mean error than both at every horizon.

\section{Conclusions}
\SMNVAR{} offers a compact approach to nonlinear forecasting by organizing polynomial features within small delay blocks and allocating those blocks logarithmically across time scales. The block structure limits the cost of nonlinear expansion, while the dilation schedule provides extended memory without sacrificing recent temporal detail. Under fixed architectural defaults, memory design reduces to one interpretable quantity, the receptive field $F$, whose choice can draw on knowledge of the relevant time scales. The two experiments support this design from complementary sides. In the controlled fast--slow system, \SMNVAR{} is the only geometry that performs consistently well on both tasks at both scale separations, and neither of its components alone reproduces its hidden-state advantage under strong separation. On the archive, it has the lowest overall error of the fifteen models with $32.1\%$ fewer features on average than the conventional NGRC grids, and the paired tests separate it from \SMNVAR{}-uniform in every horizon group and from both NGRC grids at short and intermediate horizons.

\SMNVAR{} is presented here in a basic configuration with fixed parameters,
and evaluated on scalar observations of simulated dynamical systems in
multi-step prediction. Future work will extend the framework and its
evaluation to free-run simulation, exogenous inputs and real-world datasets.
A systematic study of the parameters will follow, so that every model can be
compared in its best configuration, as will broader comparisons with other
identification and forecasting methods. In its present form, \SMNVAR{} is a
simple, deterministic and competitive baseline for forecasting benchmarks,
including comparisons with foundation models.

\section*{DECLARATION OF GENERATIVE AI AND AI-ASSISTED TECHNOLOGIES IN THE WRITING PROCESS}
During the preparation of this work, the author used Claude Code (Anthropic) to assist with
coding, manuscript revision, and LaTeX preparation. After using this tool, the
author reviewed and edited the content as needed and takes full responsibility
for the content of the published article.

\bibliography{bibliography}

\end{document}